\PassOptionsToPackage{hyphens}{url}
\documentclass[letterpaper,10pt,conference]{ieeeconf}

\IEEEoverridecommandlockouts
\usepackage{graphicx}
\usepackage{amsmath}
\usepackage{amssymb}
\usepackage{booktabs}
\usepackage[table]{xcolor}
\usepackage{multirow}
\usepackage{pifont}
\usepackage{algorithm}
\usepackage{algpseudocode}
\usepackage{placeins}
\usepackage{hyperref}
\usepackage{caption}
\usepackage{cite}
\newcommand{\cmark}{\ding{51}}
\newcommand{\xmark}{\ding{55}}


\definecolor{oursgreen}{RGB}{215,242,220}
\definecolor{poscolor}{RGB}{0,150,0}
\definecolor{negcolor}{RGB}{200,0,0}

\title{\LARGE \bf
Rethinking Efficient Multi-view 3D Geometric Perception by Exploiting Pretrained Registers as Cross-frame Proxies
}

\author{Xuefeng~Jiang$^{1,*}$,
        Zibin~Geng$^{2,*}$,
        Yuan~Ma$^{3,*}$,
        Jia~Li$^{4}$,
        Peijin~Jia$^{3}$,
        Sheng~Sun$^{2}$,\\
        Wenke~Huang$^{5}$,
        Guoping~Pan$^{3,6}$,
        Yi~Cheng$^{3,6}$,
        Yuheng~Wang$^{1}$,
        Liujiang~Yan$^{1,\dagger}$,
        and Ke~Wang$^{1,\dagger}$%
\thanks{$^{1}$KargoBot.
        $^{2}$University of Chinese Academy of Sciences.
        $^{3}$Tsinghua University.
        $^{4}$The Chinese University of Hong Kong, Shenzhen.
        $^{5}$Nanyang Technological University.
        $^{6}$Zerith Robotics.}%
\thanks{$^{*}$ Equal contributions. $^{\dagger}$ Corresponding Authors.}
\thanks{E-mails for contact and discussion:
        \texttt{jiangxuefeng@kargobot.ai} and \texttt{gengzibin25@mails.ucas.ac.cn}}%
\thanks{This work has been submitted to the IEEE for possible publication. Copyright may be transferred without notice, after which this version may no longer be accessible.}
}

\begin{document}

\maketitle
\thispagestyle{empty}
\pagestyle{empty}

\begin{abstract} 
Visual Geometry Grounded Transformer (VGGT) delivers strong Performance across multi-view 3D geometric perception tasks, yet its quadratic global attention overhead hinders efficient inference especially for long sequences. 
Most of existing training-free methods mitigate this concern by pruning or merging image patch tokens, inevitably losing dense spatial cues and also overlooking the role of pretrained register tokens. Through a fine-grained layer-wise analysis, we unveil a critical insight: The pretrained register tokens of VGGT inherently serve as compact cross-frame proxies, enabling inter-frame information aggregation without dense patch-to-patch interactions. Motivated by this finding, we present \texttt{VGGT-R}, a training-free framework that repurposes register tokens to reduce the global attention overhead of VGGT while preserving its geometric performance.
We split the network into an early geometric front-end and a geometric back-end with two tailored strategies.
The front-end adopts \emph{restricted attention} to route cross-frame communication solely via registers, eliminating patch-to-patch interactions and cutting attention computation by about 99\%; the back-end uses \emph{register-guided token selection} to pick informative patch keys and values, retaining all queries and spatial cues for dense prediction. 
Without explicit token pruning or merging, \texttt{VGGT-R} remains competitive performance against its counterparts over comprehensive geometric tasks across multiple datasets. 
Specifically, on 7-Scenes, it improves depth estimation and point-cloud reconstruction metrics by up to 16.7\% and 28.1\%, and also achieves a \(3.2\times\) speedup over \texttt{VGGT} given 1,000 input frames. Our code is released at: \url{https://gezbww.github.io/VGGT-R/}.
\end{abstract}

\section{Introduction}

Recent feed-forward 3D foundation models directly predict scene geometry from multi-view images~\cite{dust3r,fast3r,pi3}, providing a direct yet powerful alternative to classical reconstruction pipelines~\cite{schoenberger2016sfm,schoenberger2016mvs}.
Among recent feed-forward approaches, the state-of-the-art model VGGT~\cite{vggt_base} uses a multi-layer Transformer architecture to jointly reason over multiple input frames. 
It represents each frame with \(\kappa\) patch tokens and five special tokens (i.e. one camera token and four register tokens).
Each layer contains a frame attention block that models interactions within each individual frame and a dense and heavy global attention block that aggregates information across all tokens from all frames. It is worth noting that for a standard VGGT input size of \(518 \times 518\) pixels, each frame is represented by 1,369 patch tokens (i.e., \(\kappa = 1,369\)). For \(S\) input frames, the global block processes \(N = S(\kappa + 5)\) tokens and yields \(\mathcal{O}(N^2)\) attention cost~\cite{fastvggt,flashvggt}.
Therefore, this quadratic computational overhead makes the global attention block a critical inference bottleneck for multi-view inputs, hindering the deployment of VGGT-related applications on resource-constrained consumer devices such as smartphones and handheld cameras. 

\begin{figure}[tbp]
    \centering
    \includegraphics[width=\columnwidth]{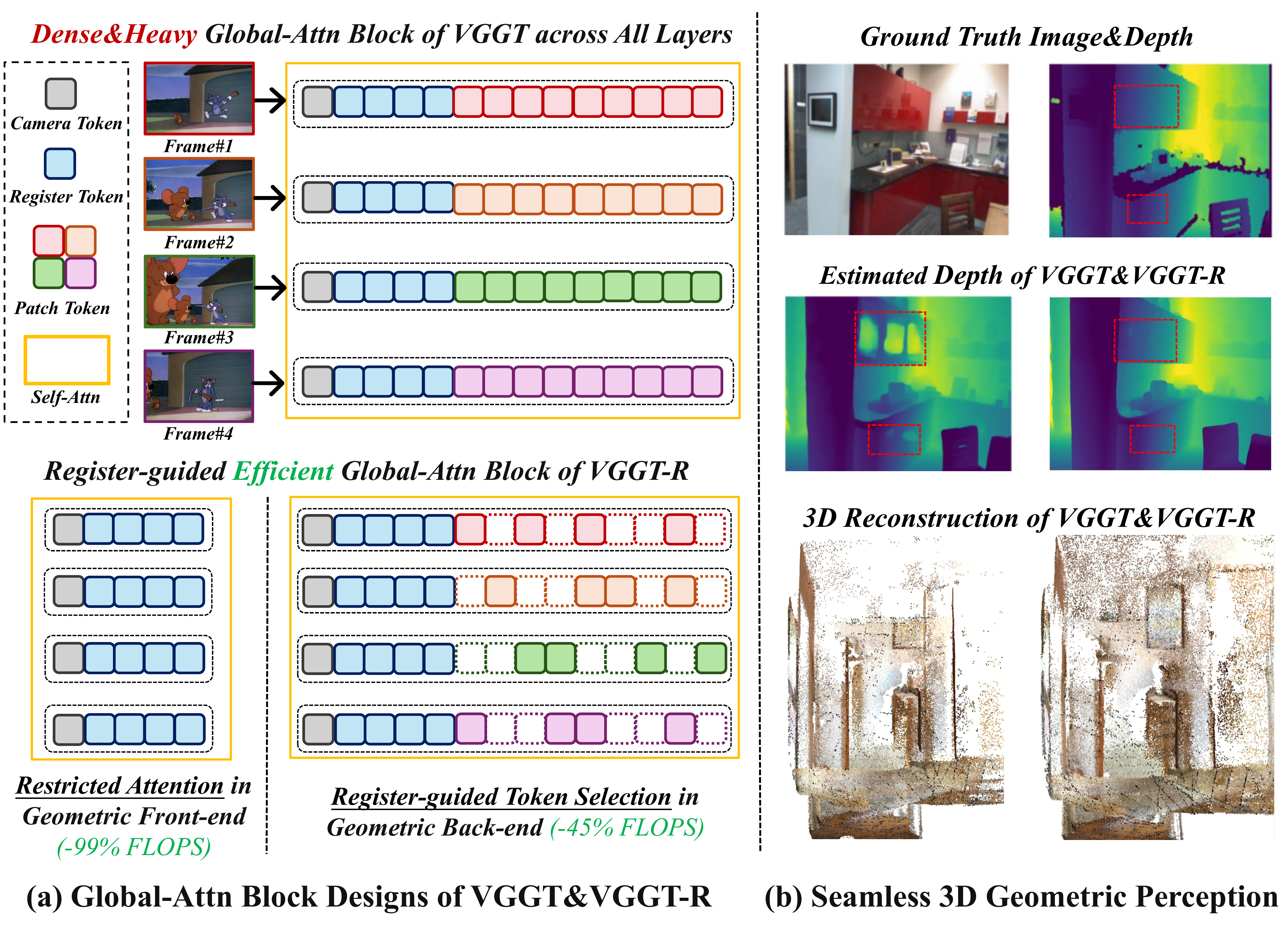}
    \caption{Global attention block designs between the original VGGT and our proposed \texttt{VGGT-R} with corresponding 3D geometric perception illustration.}
    \label{fig:teaser}
\end{figure}

To mitigate this bottleneck without costly retraining, training-free acceleration has emerged as a practical paradigm for pretrained VGGT models~\cite{fastvggt,httm,avggt,regimevggt,svggt}. 
However, existing methods primarily focus on explicit patch-token reduction, such as pruning or merging, while merely retaining camera and register tokens as passive bystanders~\cite{fastvggt,httm,avggt}. Such direct patch-centric reduction inevitably discards fine-grained visual and geometric cues and disrupts spatial structures critical for dense prediction. 
Meanwhile, it leaves the pretrained registers in VGGT largely underexploited, even though they inherently serve as compact latent buffers for aggregating global context~\cite{vitRegisters}.
This motivates a natural yet unexplored question: Rather than passively keeping registers while discarding patches, can we actively leverage these pretrained register tokens as global aggregators to mediate cross-frame interactions, thereby efficiently streamlining global attention without pruning patch tokens or retraining?

To investigate this possibility, we firstly conduct a layer-wise sensitivity analysis by replacing individual dense global attention blocks with register-guided attention, where cross-frame interactions are routed solely through camera and register tokens\footnote{In this study, the camera token is regarded as a special register token within the pretrained VGGT.}. 
As shown in Fig. \ref{fig:layerwise-global-register}, the resulting performance sensitivity varies markedly across network depth, revealing that dense patch-to-patch interactions across frames are not equally essential at every layer. 
This depth-dependent behavior indicates that registers play distinct roles at different stages of geometric reasoning, motivating us to partition the multi-layer backbone into a shallow geometric front-end and a deeper geometric back-end. 
Accordingly, we introduce \texttt{VGGT-R}, a training-free framework illustrated in Fig.~\ref{fig:teaser}(a). 
For the front-end, \emph{Restricted Attention} channels cross-frame communication exclusively through camera and register tokens, bypassing costly patch-to-patch attention across views. 
For the back-end, \emph{Register-Guided Token Selection} scores each patch using special token relevance, local structural variation, and cross-frame novelty to retain informative patch keys and values while preserving all queries for dense prediction. 
Through this efficient orchestration, both strategies sparsify cross-token interactions while maintaining the full token sequence, reducing attention computation (FLOPs) per global block by approximately \(99\%\) in the front-end and \(45\%\) in the back-end.

Beyond improving computational efficiency, selectively restricting dense patch-token interactions mitigates the spread of unreliable correspondences across frames. 
Specifically, dense global attention among all patch tokens tends to amplify matching ambiguities caused by challenging visual signals such as reflective object surfaces, often yielding spurious geometry~\cite{Guo_2022_CVPR,Shi_2023_ICCV}. 
As highlighted by the red boxes in Fig.~\ref{fig:teaser}(b), vanilla VGGT hallucinates the depth artifacts on reflected content, whereas \texttt{VGGT-R} effectively suppresses these artifacts. 
Consequently, extensive experiments confirm that \texttt{VGGT-R} improves the accuracy-efficiency trade-off of pretrained VGGT across depth estimation, point-cloud reconstruction, and camera pose estimation. To sum up, our main contributions are outlined as follows:
\begin{itemize}
    \item We reveal an underestimated capability of the pretrained
    registers of VGGT: At specific global-attention blocks, we support
    cross-frame aggregation without patch-to-patch interactions.
    Layer-wise interventions further show that this capability varies
    substantially across the aggregator.
    
    \item We introduce \texttt{VGGT-R}, a training-free, layer-aware
    acceleration method. \emph{Restricted Attention} confines the queries of
    selected front-end blocks to the camera and register tokensin the front-end, while
    \emph{Register-Guided Token Selection} selects a reduced set of keys and values in the back-end. Moreover, the original token layout and prediction heads remain unchanged.
    
    \item Extensive experiments demonstrate that the proposed \texttt{VGGT-R} achieves substantial acceleration while preserving the competitive performance across camera pose estimation, depth estimation and 3D reconstruction tasks over three common benchmark datasets, which achieves a better trade-off between efficiency and accuracy. 
\end{itemize}

\section{Related Work}

\subsection{Feed-Forward 3D Reconstruction}

Recent feed-forward 3D reconstruction has shifted multi-view geometry from
optimization-heavy pipelines toward direct scene prediction from
uncalibrated images. 
DUSt3R~\cite{dust3r} pioneered this paradigm by
regressing two-view point maps in a shared coordinate frame, and
MASt3R~\cite{mast3r} augmented the representation with dense descriptors
for robust image matching. However, extending pairwise predictions to
image collections still requires separate pair selection and global
alignment. MUSt3R~\cite{mustr3} and Fast3R~\cite{fast3r} address this
limitation by jointly reasoning over multiple frames and predicting their
geometry in a common frame. This progression culminates in
VGGT~\cite{vggt_base}, which alternates frame-wise and global attention
to jointly estimate cameras, depth, point maps, and tracks within a
unified feed-forward transformer. More recently, \(\pi^3\)~\cite{pi3}
removes VGGT's dependence on a fixed reference view through a fully
permutation-equivariant formulation. Despite their strong performance,
these models rely on dense cross-frame attention whose cost grows
quadratically with the number of image tokens, making efficient
long-sequence inference a critical challenge.

\subsection{Efficient Visual Geometry Transformers}

Existing approaches improve scalability by restructuring view processing
or reducing computation within the model. At the view level,
SwiftVGGT~\cite{swiftvggt} and diversity-aware
partitioning~\cite{diversityvp} divide large collections into tractable
groups, whereas CUT3R~\cite{cut3R} and
StreamVGGT~\cite{streamvggt} support sequential reconstruction through
persistent scene states and cached historical features, respectively.
At the model level, training-free methods modify the forward flow of the pretrained model.
FastVGGT~\cite{fastvggt} reduces token sequences based on reference
frames and token saliency. AVGGT~\cite{avggt} replaces early global
attention with frame attention and subsamples later keys and values,
whereas RegimeVGGT~\cite{regimevggt} applies layer dependent token
merging and protected key and value downsampling. These attempts avoid the additional data and optimization required for model adaptation. Training-aware method LiteVGGT~\cite{litevggt} combines finetuning of the aggregator and prediction heads on
multiple datasets with FP8 quantization.
Recently, one concurrent work VGGT-\(\Omega\)~\cite{vggt_omega}, the official
successor to VGGT, demonstrates that registers can
support compact communication across frames, but requires re-training
a redesigned architecture. 
However, \texttt{VGGT-R} instead uncovers
this capability in the registers already learned by vanilla VGGT and
uses it for acceleration without additional data or re-training. 

\section{Method}

\subsection{Preliminaries}
\label{sec:preliminaries}
\paragraph{Notations.}
Given \(S\) input images, VGGT employs the DINOv2
encoder~\cite{dinov2} to extract \(\kappa\) patch tokens
\(\mathbf{P}_s\in\mathbb{R}^{\kappa\times d}\) from each view \(s\) where $d$ denotes the dimension of hidden states.
A camera token \(\mathbf{c}_s\) and \(R=4\) register tokens
\(\mathbf{R}_s\) are then appended to each frame.
We collectively denote the camera and register tokens as special tokens
\(\mathbf{Z}_s=[\mathbf{c}_s;\mathbf{R}_s]\). Thus, each view contains \(T=R+1=5\) special tokens. Since the camera token functions as a persistent information-aggregation latent, we could roughly regard it as a task-specific register token in this work. 
The per-view token sequence is written as
\(\mathbf{X}_s=[\mathbf{Z}_s;\mathbf{P}_s]\), while concatenating all
frames produces the global sequence
\(\mathbf{X}=[\mathbf{X}_1;\ldots;\mathbf{X}_S]\) containing
\(N=S(\kappa+T)\) tokens. 
The backbone of VGGT comprises \(L=24\) alternating-attention blocks.
Each block first applies frame-wise attention independently to
each per-view sequence \(\mathbf{X}_s\), followed by global
self-attention over the concatenated sequence \(\mathbf{X}\) from all frames.

\begin{figure*}[t]
    \centering
    \includegraphics[width=\linewidth]{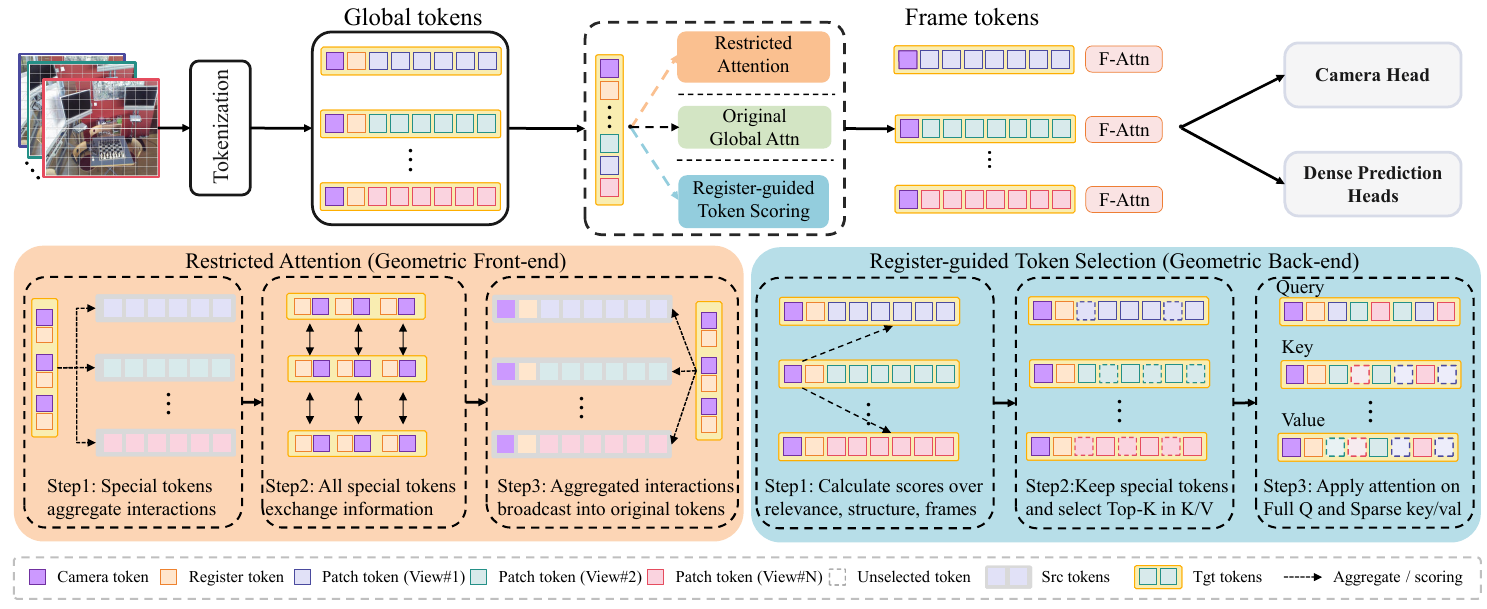}
    \caption{
    \textbf{The overall framework of \texttt{VGGT-R}.}
    To alleviate the quadratic cost of dense global attention, \texttt{VGGT-R} applies training-free, layer-aware modifications, illustrated for one representative block per stage.
    For front-end blocks, \emph{restricted attention} is used to replace original heavy global patch-to-patch attention computation by routing cross-frame interaction through VGGT's existing register tokens. Src tokens provide key/value context, whereas only Tgt tokens are updated.
    In the remaining back-end blocks, the designed \emph{register-guided token selection} strategy compresses keys and values to top-K informative patches while preserving full queries. F-Attn denotes the frame attention computation within a frame.
    }
    \label{fig:overview}
\end{figure*}

\paragraph{Global attention.}
In each global block, standard multi-head self-attention allows every
token in \(\mathbf{X}\) to attend to all other tokens across all frames.
Since the global sequence contains \(N=S(\kappa+T)\) tokens, dense global
attention has a computational complexity of
\(\mathcal{O}(N^2d)\), which grows quadratically with the number of
input frames \(S\). 
This quadratic cross-frame computation constitutes a major efficiency
bottleneck of VGGT. Therefore, \texttt{VGGT-R} attempts to address this bottleneck by replacing selected global-attention
blocks with efficient register-guided designs. The proposed
approach illustrated in Fig.~\ref{fig:overview} requires neither weight updates nor additional learned
parameters, while preserving the original \(N\)-token organization and
prediction heads.

\subsection{Layer-wise Analysis of Global Attention}
\label{sec:layer_analysis}

\begin{figure}[tbp]
    \centering
    \includegraphics[width=\columnwidth]{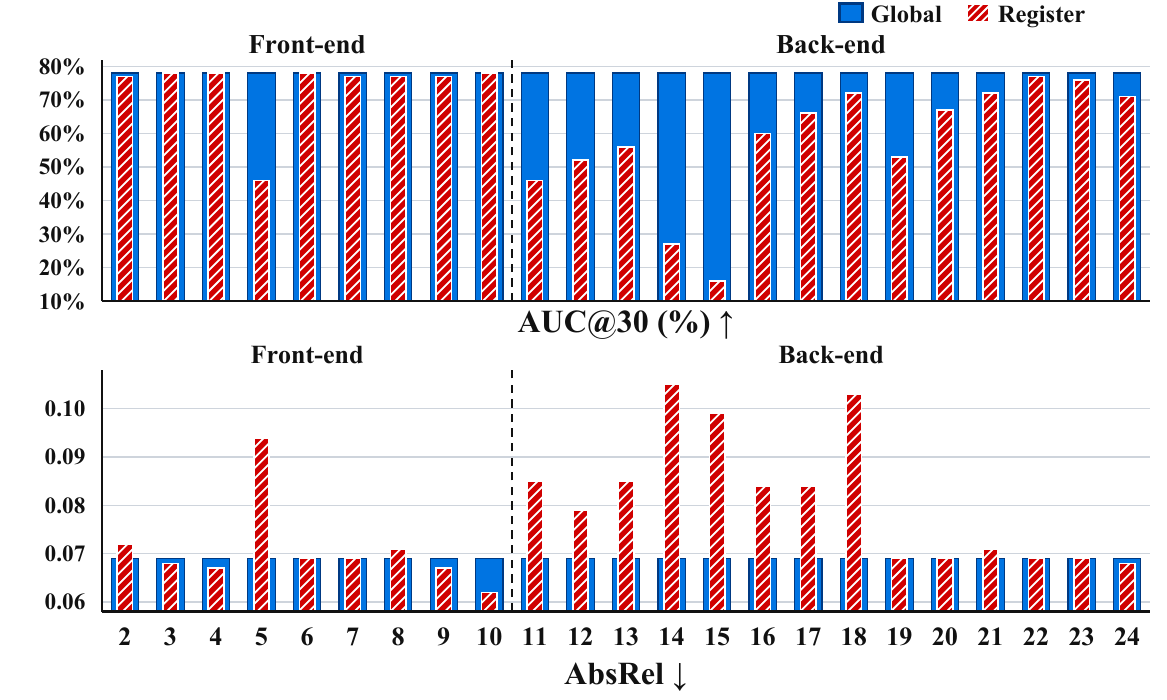}
    \caption{Fine-grained layer-wise comparison between the original global attention and
    register-guided replacement.}
    \label{fig:layerwise-global-register}
\end{figure}

To identify global-attention layers that can be safely optimized, we conduct a preliminary experiment which evaluates
the performance by applying the register-guided operator to one global layer at one
time. Let \(M_{\mathrm{G}}\) denote the metric of the original model and
\(M_{\mathrm{R}}^{(l)}\) the corresponding metric when the global-attention
operator at layer \(l\) is replaced. We define the layer-wise change as:
\begin{equation}
    \Delta M^{(l)} = M_{\mathrm{R}}^{(l)} - M_{\mathrm{G}}.
    \label{eq:layerwise-change}
\end{equation}
A negative change indicates degradation for AUC@30, whereas a
positive change indicates degradation for AbsRel.
As shown in Fig.~\ref{fig:layerwise-global-register}, the effect of the
register-guided replacement varies substantially across layers. This
non-uniform sensitivity is consistent with prior observations that attention
modules at different Transformer depths exhibit markedly different levels of
importance and redundancy~\cite{michel2019sixteen}, motivating efficient ViT
methods to perform token reduction progressively or only at selected
layers~\cite{rao2021dynamicvit}. Moreover, register tokens provide
dedicated latent spaces for internal computation~\cite{vitRegisters},
suggesting that they can approximate global information exchange when a layer
does not require dense patch-to-patch interactions. Empirically, most
front-end layers exhibit only small performance differences,
whereas layers 11-18 form the primary sensitivity region. The fifth layer is an exception, as it serves as a cache layer and therefore exerts a comparatively larger influence on model performance. These observations motivate a stage-wise design: using the tenth layer as the boundary, we divide \texttt{VGGT-R} into a front-end and a back-end. The front-end permits a more aggressive acceleration strategy due to its relatively low sensitivity, whereas the back-end requires a finer-grained design to preserve performance in more sensitive layers.

\textit{Remark (Distinction from AVGGT):} AVGGT \cite{avggt} also performs layer-wise analysis on VGGT and proposes a training-free acceleration scheme, yet the two differ in analytical perspectives and mechanism design. AVGGT focuses on partitioning layers and compressing keys and values from the perspective of patch spatial correspondence and fixed grid subsampling. In contrast, starting from layer sensitivity, we explore the proxy role of register tokens in cross-frame information aggregation. We adopt constrained attention at the front end and filter keys and values at the back end by combining correlation, local structural changes and cross-frame novelty, so as to preserve more complete geometric details while reducing computational overhead.

\subsection{Restricted Attention}
\label{sec:restricted_attention}

We propose \emph{Restricted Attention} (RA), a
layer-aware replacement for front-end. RA is applied only to the
low-sensitivity layer set \(\mathcal{L}_{\mathrm{RA}}\). This selective design
reduces redundant cross-frame interactions without substantially disturbing
the pretrained representation hierarchy.
For the \(l\)-th global block, let
\(\mathbf{X}^{(l)}\in\mathbb{R}^{N\times d}\) denote the complete input
sequence. RA uses the
\(ST\) camera and register tokens as queries and the complete \(N\)-token
sequence as keys and values. Thus, all special tokens can aggregate information
from each view while dense patch-to-patch interactions are removed. No token is discarded and the original token layout and prediction heads remain unchanged.
Dense global attention computes an \(N\times N\) attention-score matrix,
whereas RA requires only an $ST\times N$ matrix. Given the total input token size $N=S(\kappa+T)$, the reduction
in attention-score computation is shown below:
\begin{equation}
    \eta_{\mathrm{RA}}
    = 1-\frac{S\times T\times N}{N^2}
    = 1-\frac{T}{\kappa+T}.
    \label{eq:ra_reduction}
\end{equation}
Under our configuration, RA removes approximately \(99.64\%\) of 
attention-score computation in each replaced global block.

\subsection{Register-Guided Token Selection}
\label{sec:token_scoring}

For back-end, we assign an importance score to each patch
token \(\mathbf{p}_{s,i}^{(l)}\) according to three complementary cues:
special-token relevance, local structural variation and cross-frame novelty.
To combine heterogeneous signals, we apply frame-wise min-max normalization,
denoted by \(\operatorname{Norm}_s(\cdot)\), over the \(\kappa\) patch tokens of
each view. For any token \(\mathbf{x}\), we use
\(\overline{\mathbf{x}}=\mathbf{x}/(\|\mathbf{x}\|_2+\epsilon)\)
to denote its \(\ell_2\)-normalized representation.

\paragraph{Special-token relevance.}
The camera token captures view-dependent information, while the register
tokens provide compact summaries of globally relevant content. We combine
their maximum cosine responses as:
\begin{equation}
\Phi_{s,i}^{(l)}
=
w_c
\left\langle
\overline{\mathbf{p}}_{s,i}^{(l)},
\overline{\mathbf{c}}_s^{(l)}
\right\rangle
+
w_r
\max_{1\leq j\leq R}
\left\langle
\overline{\mathbf{p}}_{s,i}^{(l)},
\overline{\mathbf{r}}_{s,j}^{(l)}
\right\rangle ,
\label{eq:special_relevance}
\end{equation}
where \(w_c\) and \(w_r\) control the contributions of camera- and
register-based relevance, respectively.

\paragraph{Local structural variation.}
We reshape \(\kappa=HW\) patch tokens into an \(H\times W\) grid.
Let
\(
d_{\cos}(\mathbf{a},\mathbf{b})
=
[1-\operatorname{cos}(\mathbf{a},\mathbf{b})]_{+}
\)
denote the non-negative cosine distance. We define:
\begin{equation}
L_{s,u,v}^{(l)}
=
\operatorname{Norm}_s\!\left(
\underset{q\in\mathcal{G}(u,v)}{\operatorname{Avg}}
d_{\cos}\!\left(
\mathbf{p}_{s,u,v}^{(l)},\mathbf{p}_{s,q}^{(l)}
\right)
\right).
\label{eq:local_variation}
\end{equation}
Here, \(\mathcal{G}(u,v)\) denotes the valid four-connected neighborhood.
A larger \(L_{s,u,v}^{(l)}\) indicates a locally distinctive patch, such as
one near a geometric or appearance boundary.
\paragraph{Cross-frame novelty.}
To reduce redundancy across frames, we compare each patch with the average
representation at the same patch index in the remaining frames:
\begin{equation}
\label{eq:cross_view_mean}
\boldsymbol{\mu}_{-s,i}^{(l)}
=
\frac{1}{S-1}
\sum_{\substack{t=1\\t\neq s}}^{S}
\overline{\mathbf{p}}_{t,i}^{(l)}.
\end{equation}
Let \(\overline{\boldsymbol{\mu}}_{-s,i}^{(l)}\) denote the normalized
version of \(\boldsymbol{\mu}_{-s,i}^{(l)}\). The novelty score is defined as follows where a higher value indicates content that is less well represented by other frames: 

\begin{equation}
\label{eq:cross_view_novelty}
\nu_{s,i}^{(l)}
=
\operatorname{Norm}_s\!\left(
\left[
1-
\left\langle
\overline{\mathbf{p}}_{s,i}^{(l)},
\overline{\boldsymbol{\mu}}_{-s,i}^{(l)}
\right\rangle
\right]_+
\right).
\end{equation}

\begin{figure}[tbp]
    \centering
    \includegraphics[width=\columnwidth]{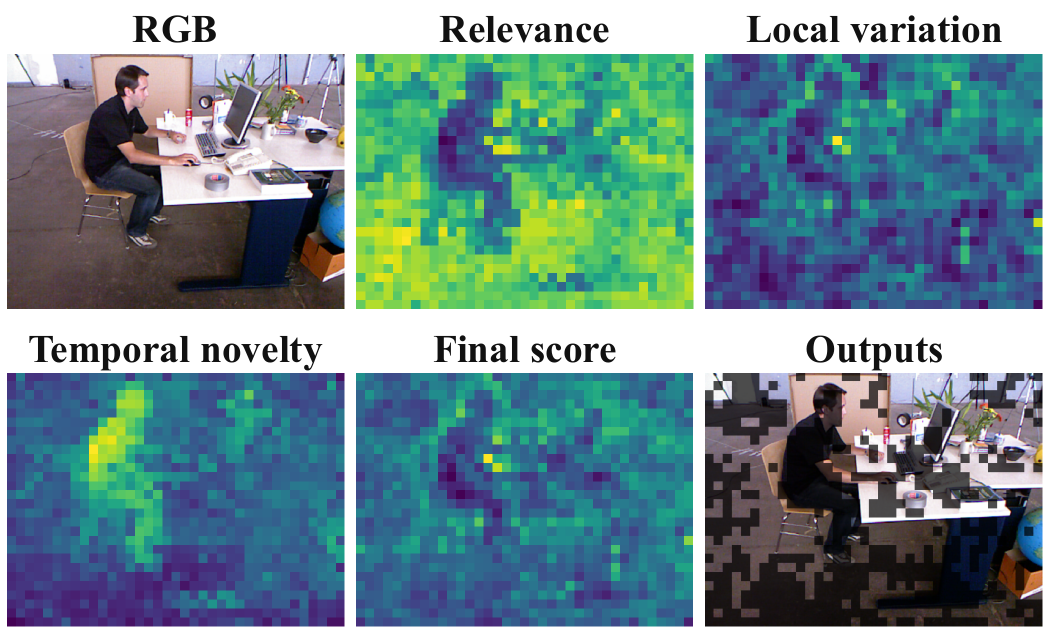}
    \caption{Illustration of token-selection of \texttt{VGGT-R}.}
    \label{fig:score}
\end{figure}

\paragraph{Unified score and token selection.}

These three signals are combined into a unified importance score after per-view normalization. At layer \(l\), we retain the top-ranked \(k_l=\max\!\left(k_{\min},\lceil \rho_l \kappa\rceil\right)\) patch tokens from each view, where \(\rho_l\) denotes the layer-dependent retention ratio and \(k_{\min}\) specifies the minimum patch budget. Camera and register tokens are excluded from the ranking and are always retained.
As shown in Fig.~\ref{fig:score}, the three scoring cues capture complementary semantic, structural and temporal information. Their integration produces a more discriminative score map, enabling \texttt{VGGT-R} to preserve informative regions while suppressing redundant tokens.

\section{Experiments}

\subsection{Experimental Settings}

\textbf{Datasets.} Our evaluation is based on three common benchmark datasets: 7-Scenes~\cite{7scenes}, ScanNet \cite{scannet} and NRGBD \cite{nrgbd}. 
Following FastVGGT \cite{fastvggt}, we uniformly select 50 scenes from 1,500 scenes in ScanNet to establish a reproducible evaluation subset ScanNet-50.

\textbf{Baselines.} 
We compare \texttt{VGGT-R}  with open-sourced methods including the original VGGT \cite{vggt_base}, alternative 3D reconstruction methods including CUT3R \cite{cut3R}, Fast3R \cite{fast3r} and StreamVGGT \cite{streamvggt}, and training-free acceleration counterparts FastVGGT \cite{fastvggt}, AVGGT \cite{avggt} and RegimeVGGT \cite{regimevggt}.  

\textbf{Evaluation Metrics.} 
Following previous works \cite{vggt_base,fastvggt}, our evaluation considers depth estimation, point cloud reconstruction, and camera pose estimation: \textbf{(1)} For depth estimation, we report AbsRel, SqRel, RMSE, and the threshold accuracies $\delta_1$, $\delta_2$ and $\delta_3$ after aligning the predicted depths at the sequence level. \textbf{(2)} For point cloud reconstruction, we use accuracy (Acc.), completeness (Comp.) and normal consistency (NC); \textbf{(3)} For camera pose estimation, we report ATE, R-rot, R-tr, TTA, ACC and AUC at angular thresholds of $5^{\circ}$, $15^{\circ}$ and $30^{\circ}$.

\textbf{Implementation Details.} Following \cite{fastvggt}, we utilize the FlashAttention-2 \cite{dao2024flashattention2} integrated for efficient inference. Experiments are repeated and averaged for thrice.
All experiments are conducted on a workstation equipped with an NVIDIA A800 80G GPU. 

\subsection{Main Experiments}
Herein, we analyze the main experimental results from three main tasks, respectively. 

\textbf{Depth Estimation.} As shown in Tab.\ref{tab:frame_depth}, \texttt{VGGT-R} achieves the best results across all depth metrics on the 7-scenes under different frame settings. Compared with FastVGGT, \texttt{VGGT-R} reduces RMSE by about 5.0\% and 5.2\% at 100 and 200 frames, respectively. 
With 500 input frames, \texttt{VGGT-R} further reduces RMSE to 0.233 and increases $\delta_1$ to 0.938. Compared with vanilla VGGT, this represents a \(7.6\%\) reduction in RMSE and a \(0.90\%\)
improvement in \(\delta_1\). This indicates that \texttt{VGGT-R} effectively exploits all frames without performance degradation. 
These results demonstrate the superior accuracy, stability and sequence scalability of \texttt{VGGT-R}. Tab.~\ref{tab:vggtr_depth_frames} highlights the favorable long-sequence scalability of \texttt{VGGT-R}. Depth estimation accuracy remains stable across 20 to 500 frames with minimal variation, and further improves at 1,000 frames. These results confirm that \texttt{VGGT-R} effectively leverages large-scale multi-view information while maintaining robust performance.

\begin{table}[htbp]
\centering
\caption{Depth estimation performance of \texttt{VGGT-R} across input frame counts.
The \textbf{best} and \underline{second-best} results for each metric
are marked based on the unrounded values.}
\label{tab:vggtr_depth_frames}
\setlength{\tabcolsep}{9pt}
\begin{tabular}{@{}cccccc@{}}
\toprule\toprule
\textbf{Frame}
& AbsRel$\downarrow$
& RMSE$\downarrow$
& RMSE-log$\downarrow$
& $\boldsymbol{\delta_1}\uparrow$
& $\boldsymbol{\delta_3}\uparrow$ \\
\midrule

20
& 0.066
& \underline{0.232}
& 0.126
& 0.939
& 0.993 \\

30
& 0.066
& 0.235
& 0.125
& \underline{0.940}
& 0.993 \\

50
& 0.067
& 0.238
& 0.126
& 0.937
& 0.993 \\

100
& 0.066
& 0.238
& 0.126
& 0.937
& 0.993 \\

200
& \underline{0.066}
& 0.236
& 0.125
& 0.937
& 0.993 \\

500
& 0.066
& 0.233
& \underline{0.124}
& 0.938
& \underline{0.993} \\

1000
& \textbf{0.063}
& \textbf{0.214}
& \textbf{0.117}
& \textbf{0.946}
& \textbf{0.995} \\

\bottomrule
\end{tabular}

\end{table}

\begin{table}[htbp]
\centering
\caption{Depth estimation quality across input frame counts.
Within each frame count, the \textbf{best} and \underline{second-best}
results for each metric are determined using the unrounded values.}
\label{tab:frame_depth}
\small
\setlength{\tabcolsep}{1pt}
\begin{tabular*}{0.98\columnwidth}{@{\extracolsep{\fill}}lcccccc@{}}
\toprule\toprule
\textbf{Method}
& AbsRel$\downarrow$
& SqRel$\downarrow$
& RMSE$\downarrow$
& $\delta_1\uparrow$
& $\delta_2\uparrow$
& $\delta_3\uparrow$ \\
\midrule

\rowcolor{gray!15}[0pt][0pt]
\multicolumn{7}{@{}c@{}}{\textbf{100 Frames}} \\
AVGGT & 0.078 & 0.041 &0.273  &0.927 & 0.970 &0.984\\
RegimeVGGT
& 0.085 & 0.037 & 0.262 & 0.924 & 0.972 & 0.992 \\
VGGT
& 0.071 & 0.037 & 0.258 & 0.929 & 0.972 & 0.992 \\
FastVGGT
& \underline{0.069} & \underline{0.034} & \underline{0.250}
& \underline{0.931} & \underline{0.973} & \underline{0.992} \\
VGGT-R
& \textbf{0.066} & \textbf{0.031} & \textbf{0.238}
& \textbf{0.937} & \textbf{0.976} & \textbf{0.993} \\
\midrule

\rowcolor{gray!15}[0pt][0pt]
\multicolumn{7}{@{}c@{}}{\textbf{200 Frames}} \\
AVGGT & 0.075 & 0.037 &0.251  &0.928 & 0.973 &0.987\\
RegimeVGGT
& 0.078 & 0.034 & 0.252 & 0.931 & \underline{0.975} & \underline{0.993} \\
VGGT
& 0.069 & 0.036 & 0.254 & 0.930 & 0.973 & 0.992 \\
FastVGGT
& \underline{0.068} & \underline{0.034} & \underline{0.249}
& \underline{0.931} & 0.973 & 0.993 \\
VGGT-R
& \textbf{0.066} & \textbf{0.031} & \textbf{0.236}
& \textbf{0.937} & \textbf{0.977} & \textbf{0.993} \\
\midrule

\rowcolor{gray!15}[0pt][0pt]
\multicolumn{7}{@{}c@{}}{\textbf{500 Frames}} \\
AVGGT & 0.076 & 0.035 &0.267  &0.929 & 0.974 &0.990\\
RegimeVGGT
& 0.082 & 0.035 & 0.254 & 0.927 & 0.972 & 0.992 \\
VGGT
& 0.070 & 0.036 & \underline{0.253} & 0.929 & 0.973 & 0.992 \\
FastVGGT
& \underline{0.067} & \underline{0.032} & 0.254
& \underline{0.935} & \underline{0.974} & \underline{0.993} \\
VGGT-R
& \textbf{0.066} & \textbf{0.030} & \textbf{0.233}
& \textbf{0.938} & \textbf{0.977} & \textbf{0.993} \\
\bottomrule
\end{tabular*}

\end{table}

\textbf{Point Cloud Reconstruction.} As shown in Tab~\ref{tab:7scenes_pointcloud_median} and
\ref{tab:nrgbd_pointcloud}, \texttt{VGGT-R} consistently achieves
the best normal consistency across both datasets and sampling settings.
Compared with the second-best results, it improves NC by 0.141 and 0.144
on 7-Scenes, and by 0.155 and 0.182 on NRGBD, respectively. In addition, \texttt{VGGT-R} achieves either the best or second-best performance across all remaining metrics. These results demonstrate that \texttt{VGGT-R} substantially improves
surface-normal consistency while maintaining highly competitive
point-cloud accuracy and completeness.

\begin{table}[htbp]
\centering
\caption{
Point cloud reconstruction performance on the 7-Scenes dataset.
Stride denotes sampling every 3 or 10 frames.
}
\label{tab:7scenes_pointcloud_median}
\setlength{\tabcolsep}{6pt}
\begin{tabular}{@{}lcccccc@{}}
\toprule \toprule
\multirow{2}{*}{\textbf{Method}}
& \multicolumn{3}{c}{7-Scenes (Stride 3)}
& \multicolumn{3}{c}{7-Scenes (Stride 10)} \\

& Acc.$\downarrow$
& Comp.$\downarrow$
& NC$\uparrow$
& Acc.$\downarrow$
& Comp.$\downarrow$
& NC$\uparrow$ \\
\midrule
AVGGT
& 0.021
& 0.026
& 0.656
& 0.061
& 0.017
& 0.668\\
Fast3R
& 0.027
& \textbf{0.011}
& 0.627
& 0.021
& 0.013
& 0.657 \\
CUT3R
& 0.121
& 0.043
& 0.581
& 0.021
& \textbf{0.011}
& \underline{0.677} \\
VGGT
& \textbf{0.008}
& \underline{0.012}
& 0.628
& \textbf{0.008}
& 0.013
& 0.641 \\
FastVGGT
& \textbf{0.008}
& \underline{0.012}
& 0.634
& \textbf{0.008}
& \underline{0.012}
& 0.648 \\
RegimeVGGT
& \textbf{0.008}
& \underline{0.012}
& \underline{0.661}
& \textbf{0.008}
& \underline{0.012}
& 0.676 \\
\midrule
\rowcolor{gray!15}
VGGT-R
& \underline{0.010}
& \textbf{0.011}
& \textbf{0.802}
& \underline{0.010}
& \textbf{0.011}
& \textbf{0.821} \\
\bottomrule
\end{tabular}

\end{table}

\begin{table}[htbp]
\centering
\caption{
Point cloud reconstruction results on  NRGBD. 
}
\label{tab:nrgbd_pointcloud}
\setlength{\tabcolsep}{6pt}
\begin{tabular}{@{}lcccccc@{}}
\toprule \toprule
\multirow{2}{*}{\textbf{Method}}
& \multicolumn{3}{c}{NRGBD (Stride 3)}
& \multicolumn{3}{c}{NRGBD (Stride 10)} \\

& Acc.$\downarrow$
& Comp$\downarrow$
& NC$\uparrow$
& Acc$\downarrow$
& Comp$\downarrow$
& NC$\uparrow$ \\

\midrule

AVGGT 
& 0.019
& 0.015
& 0.754
& 0.036
& 0.020
& 0.764 \\

Fast3R 
& 0.036
& 0.011
& 0.732
& 0.028
& 0.013
& 0.762 \\

CUT3R 
& 0.243
& 0.090
& 0.673
& 0.064
& 0.011
& 0.775 \\

VGGT 
& \underline{0.018}
& 0.010
& 0.779
& \textbf{0.010}
& \underline{0.009}
& 0.790 \\

FastVGGT 
& 0.020
& 0.010
& \underline{0.788}
& \underline{0.011}
& 0.010
& 0.792 \\

RegimeVGGT 
& \textbf{0.014}
& \underline{0.009}
& 0.784
& \underline{0.011}
& 0.010
& \underline{0.794} \\

\midrule
\rowcolor{gray!15}
VGGT-R
& \textbf{0.014}
& \textbf{0.007}
& \textbf{0.943}
& \textbf{0.010}
& \textbf{0.007}
& \textbf{0.976} \\

\bottomrule
\end{tabular}

\end{table}



\begin{figure}[htbp]
    \centering
    \includegraphics[width=\columnwidth]{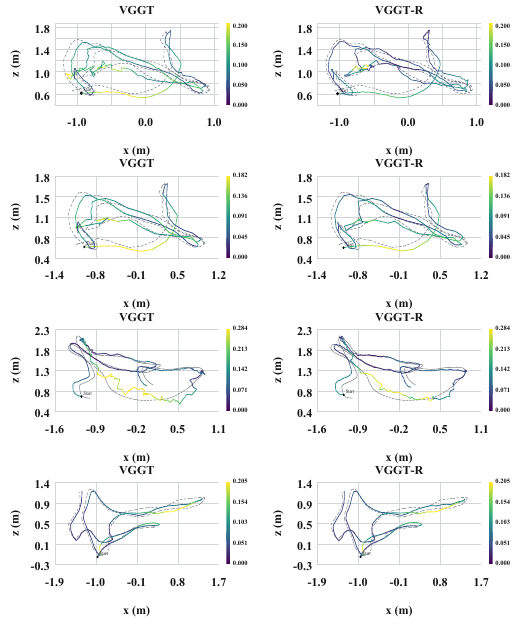}
    \caption{Camera pose illustration for VGGT\&\texttt{VGGT-R}.}
    \label{fig:trajectory}
\end{figure}

\textbf{Camera Pose Estimation.}
As shown in Tab.~\ref{tab:scannet50_camera_pose},
\texttt{VGGT-R} achieves the best or second-best result for all
evaluated metrics across all input sequence lengths. With 100 input frames,
it obtains the best ATE, R-rot and R-tr, reducing these errors by
\(32.1\%\), \(10.0\%\) and \(17.2\%\), respectively, compared with VGGT. These results indicate
that \texttt{VGGT-R} provides strong trajectory and pose accuracy for short input sequences while remaining competitive as the
sequence length increases.
As shown in Tab.~\ref{tab:camera_pose_frame_scaling},
\texttt{VGGT-R} also maintains consistently strong pose estimation
performance on 7-Scenes. 
Compared with FastVGGT, it improves AUC@30 and
ACC@30 by an average of \(0.27\) percentage points each, while reducing
TTA by approximately \(5.0\%\). Meanwhile, its average gaps from the
original VGGT are limited to only \(0.63\) percentage points in AUC@30,
\(0.23\) percentage points in ACC@30, and \(0.14^{\circ}\) in TTA. These results demonstrate that
\texttt{VGGT-R} preserves the pose accuracy of the original VGGT while
consistently outperforming the accelerated baselines across different
temporal contexts. Fig.~\ref{fig:trajectory} further visualizes the
estimated camera trajectories, showing that \texttt{VGGT-R} suppresses
cumulative pose drift and produces trajectories that align more closely
with the ground truth than those of VGGT.

\begin{table}[htbp]
\centering
\caption{Evaluation for the camera pose estimation on ScanNet-50 for various frame numbers.}
\label{tab:scannet50_camera_pose}
\setlength{\tabcolsep}{0.4pt}
\begin{tabular*}{\columnwidth}{@{\extracolsep{\fill}}clccc@{}}
\toprule \toprule
\textbf{Frames}
& \textbf{Method}
& ATE $\downarrow$
& R-rot $\downarrow$
& R-tr $\downarrow$ \\
\midrule
\multirow{4}{*}{100}
& VGGT & 0.140 & \underline{1.224} & \underline{0.058} \\
& FastVGGT & 0.141 & 1.262 & 0.061 \\
& AVGGT & 0.124 & 1.242 & 0.060 \\
& RegimeVGGT & \underline{0.098} & 1.300 & 0.064 \\
& \texttt{VGGT-R}& \textbf{0.095} & \textbf{1.102}
& \textbf{0.048} \\
\midrule
\multirow{4}{*}{300}
& VGGT & 0.145 & 0.786 & 0.040 \\
& FastVGGT & 0.142 & 0.801 & \underline{0.036} \\
& AVGGT & 0.130 & 0.811 & 0.037 \\
& RegimeVGGT & \textbf{0.095} & \underline{0.780} & 0.038 \\
& \texttt{VGGT-R}& \underline{0.106} & \textbf{0.745}
& \textbf{0.034} \\
\midrule
\multirow{4}{*}{500}
& VGGT & 0.174 & 0.963 & 0.042 \\
& FastVGGT & 0.145 & \textbf{0.627} & \underline{0.031} \\
& AVGGT & 0.127 & 0.677 & 0.034 \\
& RegimeVGGT & \textbf{0.096} & 0.680 & 0.033 \\
& \texttt{VGGT-R}& \underline{0.115} & \underline{0.655}
& \textbf{0.030} \\
\bottomrule
\end{tabular*}
\end{table}

\begin{table}[htbp]
\centering
\caption{
Evaluation for the camera pose estimation on 7-Scenes \cite{7scenes}  with the scaling input frame number.
}
\label{tab:camera_pose_frame_scaling}
\setlength{\tabcolsep}{9pt}
\begin{tabular}{clccc}
\toprule\toprule
\textbf{Frames}
& \textbf{Method}
& AUC@30$\uparrow$
& ACC@30$\uparrow$
& TTA$\downarrow$ \\
\midrule

\multirow{4}{*}{50}
& VGGT          & \textbf{78.96} & \textbf{96.24} & \textbf{6.72} \\
& FastVGGT      & 77.54          & 95.43          & 7.43 \\
& RegimeVGGT    & 44.39          & 66.42          & 21.59 \\
& AVGGT    & 77.45          & 95.14          & 7.15 \\
& \texttt{VGGT-R}       & \underline{78.22} & \underline{95.83} & \underline{6.96} \\
\midrule

\multirow{4}{*}{100}
& VGGT          & \textbf{79.74} & \textbf{96.71} & \textbf{6.23} \\
& FastVGGT      & 79.02          & 96.29          & 6.68 \\
& RegimeVGGT    & 51.87          & 72.47          & 18.53 \\
& AVGGT    & 77.68          & 96.01          & 6.42 \\
& \texttt{VGGT-R}       & \underline{79.09} & \underline{96.61} & \underline{6.33} \\
\midrule

\multirow{4}{*}{200}
& VGGT          & \textbf{79.87} & \textbf{96.84} & \textbf{6.28} \\
& FastVGGT      & 79.32          & 96.57          & 6.58 \\
& RegimeVGGT    & 54.68          & 75.94          & 18.02 \\
& AVGGT    & 78.42          & 96.55          & 6.41 \\
& \texttt{VGGT-R}       & \underline{79.38} & \underline{96.67} & \underline{6.36} \\
\bottomrule
\end{tabular}%

\end{table}


\subsection{Ablation and Sensitivity Study}
Tab.\ref{tab:7scenes-register-rega-ablation} shows that introducing geometric(Geo.) Front-end or Geo. Back-end
individually results in only a minor decrease in camera pose accuracy.
When combined, the complete \texttt{VGGT-R} maintains competitive
performance, demonstrating the effectiveness and stability of the
proposed design. Tab.\ref{tab:rega-weight-sensitivity} shows that \texttt{VGGT-R} remains relatively stable under moderate variations in the camera-geometry weighting. A geometry-dominant weighting yields stronger camera pose performance, whereas excessively increasing the camera weight leads to a gradual degradation. These results support the weighting strategy adopted in the default configuration.


\begin{table}[htbp]
  \centering
    \caption{Ablation results of the Geo. Front-end and Geo. Back-end on
  7-Scenes using 50 input frames.}
  \label{tab:7scenes-register-rega-ablation}
  \setlength{\tabcolsep}{10pt}

  \begin{tabular}{@{}ccrr@{}}
    \toprule \toprule
    \multicolumn{2}{c}{\textbf{Modules}}
    & \multicolumn{2}{c}{\textbf{Camera pose}} \\
    \cmidrule(lr){1-2}
    \cmidrule(lr){3-4}

    Geo. Front-end
    & Geo. Back-end
    & AUC@5$\uparrow$
    & AUC@15$\uparrow$
    \\
    \midrule

    \xmark & \xmark
    & 27.57
    & 63.50
     \\

    \cmark & \xmark
    & 25.48
    & 62.90
    \\

    \xmark & \cmark
    & 27.21
    & 62.67
    \\

    \cmark & \cmark
    & 25.93
    & 62.59
    \\

    \bottomrule
  \end{tabular}

\end{table}

\begin{table}[htbp]
  \centering
    \caption{Sensitivity study to the camera-geometry weighting in Geo. Back-end on 7-Scenes \cite{7scenes} using 50 input frames.}
  \label{tab:rega-weight-sensitivity}
  \small
  \setlength{\tabcolsep}{4.0pt}

  \begin{tabular}{@{}ccrrrr@{}}
    \toprule \toprule
    $w_{\rm cam}$
    & $w_{\rm reg}$
    & AUC@30$\uparrow$
    & ATE (m)$\downarrow$
    & ACC@15$\uparrow$
    & ACC@30$\uparrow$ \\
    \midrule

    0.00 & 0.35
    & 78.43
    & 0.074
    & 90.59
    & 95.96 \\

    0.05 & 0.35
    & 78.38
    & 0.074
    & 90.56
    & 95.96 \\

    0.10 & 0.35
    & 78.22
    & 0.074
    & 90.44
    & 95.83 \\

    0.20 & 0.35
    & 77.93
    & 0.076
    & 89.95
    & 95.67 \\

    0.30 & 0.35
    & 77.62
    & 0.078
    & 89.42
    & 95.48 \\

    0.40 & 0.35
    & 77.03
    & 0.083
    & 88.63
    & 94.91 \\

    \bottomrule
  \end{tabular}

\end{table}


\subsection{Qualitative and Efficiency Analysis}

\begin{figure}[htbp]
    \centering
    \includegraphics[width=\columnwidth]{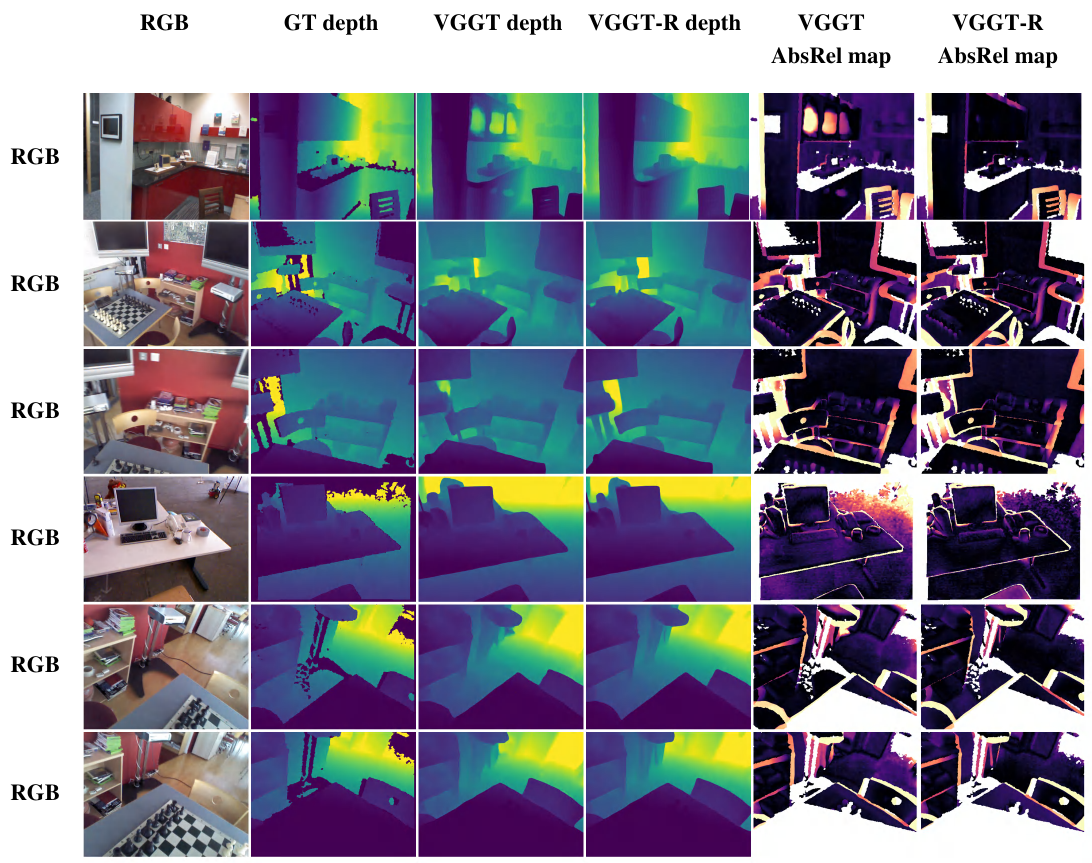}
    \caption{Depth estimation illustration for VGGT\&\texttt{VGGT-R}.}
    \label{fig:qualitative_results}
\end{figure}

\ding{182} \textbf{Qualitative Analysis.} As illustrated in Fig.~\ref{fig:qualitative_results}, \texttt{VGGT-R} produces more accurate depth estimation with reduced errors in challenging regions and object boundaries.
It also yields more coherent surface-normal estimates, indicating improved
geometric consistency and higher-quality reconstruction. 

\begin{figure}[htbp]
    \centering
    \includegraphics[width=0.9\columnwidth]{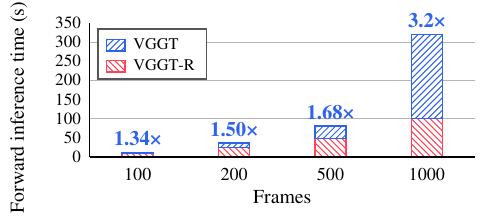}
    \caption{Inference speedup for VGGT\&\texttt{VGGT-R}.}
    \label{fig:speed}
\end{figure}

\ding{183} \textbf{Speedup Analysis.} As shown in Fig.~\ref{fig:speed}, \texttt{VGGT-R} consistently reduces forward inference time across all evaluated sequence lengths. The speedup becomes increasingly pronounced as the number of input frames grows, demonstrating the computational scalability for long-sequence processing. This highlights the effectiveness of \texttt{VGGT-R} in mitigating the rapidly increasing computational cost of large-scale multi-view inference.

\begin{figure}[htbp]
    \centering
    \includegraphics[width=0.9\columnwidth]{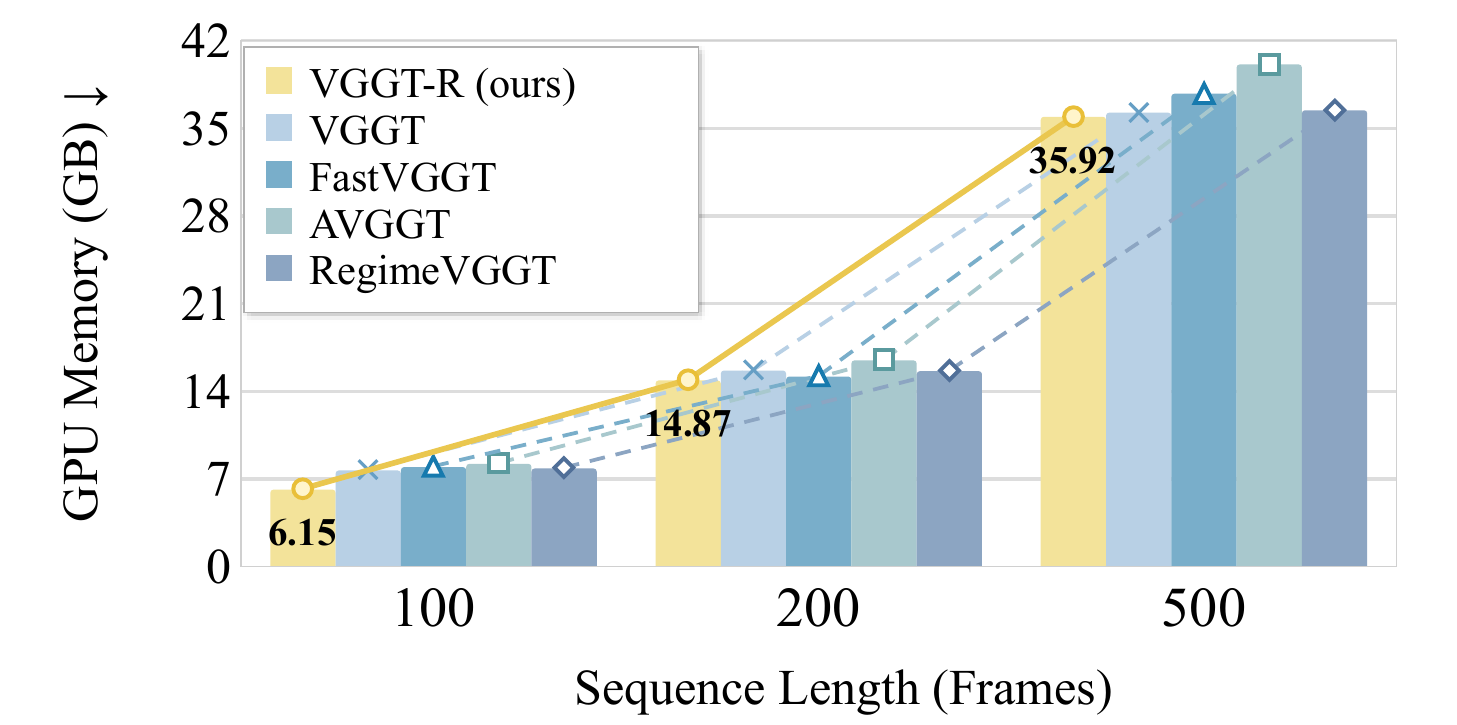}
    \caption{Inference GPU memory for different methods.}
    \label{fig:gpu}
\end{figure}

\ding{184} \textbf{GPU Memory Analysis.} As shown in Fig.~\ref{fig:gpu}, \texttt{VGGT-R}achieves the lowest GPU memory usage across all evaluated sequence lengths. For 100-frame inputs, it reduces memory consumption by 19.9\% compared with VGGT and by up to 25.1\% compared with the evaluated baselines.

\begin{figure}[htbp]
    \centering
    \includegraphics[width=0.9\columnwidth]{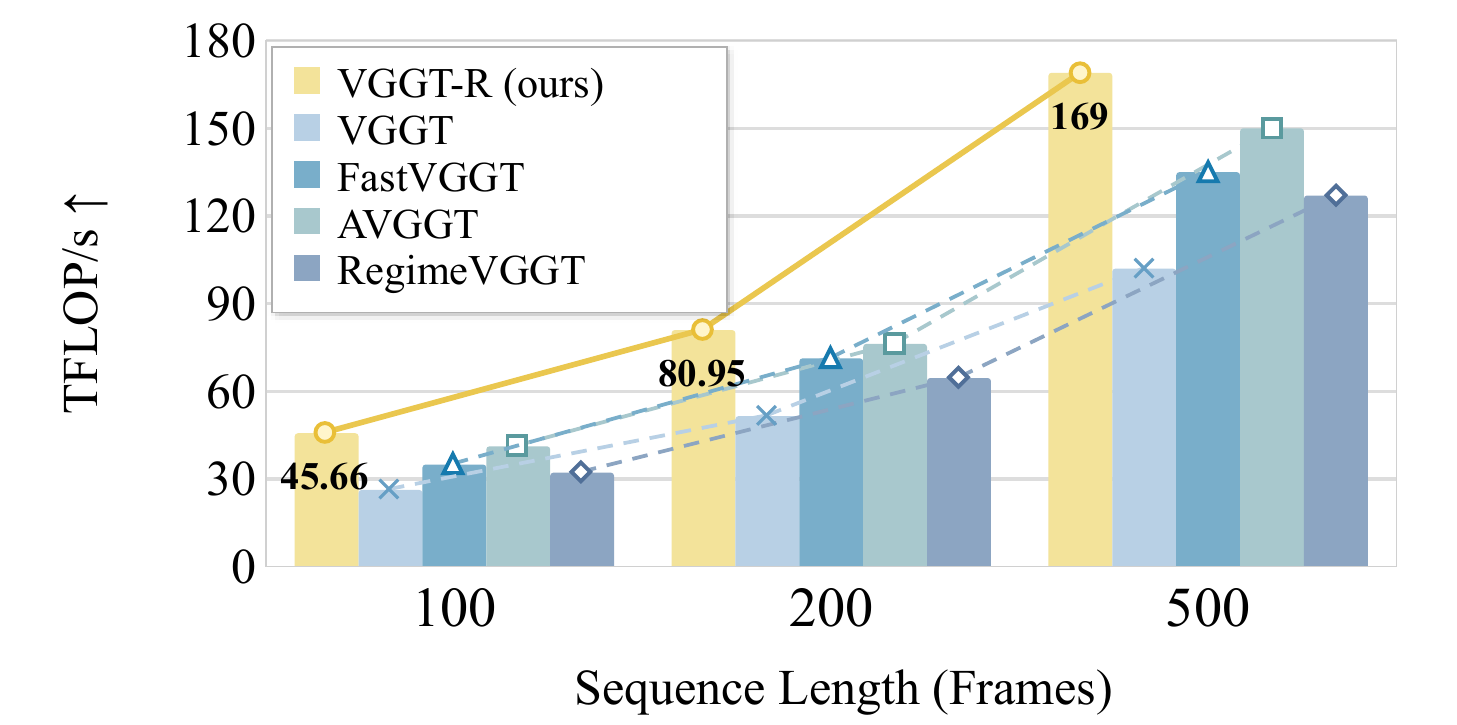}
    \caption{TFLOPS for different methods.}
    \label{fig:tglops}
\end{figure}

\ding{185} \textbf{TFLOPS Analysis.} As shown in Fig.~\ref{fig:tglops},\texttt{VGGT-R} consistently achieves the highest computational throughput. At 500 frames, it reaches 169 TFLOP/s, outperforming VGGT by 65.7\% and the second-best counterpart AVGGT by 12.7\%.

\noindent\textit{Remark (Speed--Accuracy Trade-off):} Taken together, the accuracy and efficiency analyses show that
\texttt{VGGT-R} improves the speed--accuracy trade-off of \texttt{VGGT}.
Its efficiency gains do not come at the expense of overall geometric
quality. Instead, \texttt{VGGT-R} delivers faster inference while
remaining competitive across the evaluated tasks and improving
several geometric accuracy metrics.

\section{Conclusion}

In this work, we propose a training-free framework \texttt{VGGT-R}  which elegantly exploits register tokens to accelerate VGGT. 
We firstly conduct a fine-grained layer-wise analysis which reveals the two-stage forward dynamics of VGGT, motivating the devised \emph{Restricted attention} in the geometric front-end stage and \emph{register-guided token selection} in the back-end stage.
Different from existing training-free acceleration methods, our method does not need to directly prune image tokens to better preserve geometric information across frames.
Without any re-training, \texttt{VGGT-R} achieves a 3.2$\times$ speedup on 1,000-frame inputs while remaining competitive across geometric tasks and improving depth estimation by approximately 10\% across several datasets. 
These results highlight registers as an effective interface for efficient long-sequence 3D perception.
For future works, we plan to firstly investigate both the training-aware acceleration approaches for VGGT series \cite{vggt_base, vggt_omega}, which have the potential to achieve even higher efficiency for end-to-end 3D geometric perception \cite{visprompt,fitprune,litevggt}. 
Meanwhile, we plan to further endow autonomous driving \cite{drivevggt,recogdrive,transdiffuser} and embodied applications \cite{openvla,fomovla,lightvla} with the geometric perception capabilities of VGGT and other variants.

\section*{Acknowledgement}
We appreciate the assistance and support of Liting Jiang, Leilei Li, Haowen Wang and other collegues of KargoBot.

\bibliographystyle{IEEEtran}
\bibliography{aaai2027}

\end{document}